\documentclass[preprint,12pt]{elsarticle}

\usepackage{amssymb}
\usepackage{amsmath}
\usepackage{lineno}
\usepackage{booktabs}
\usepackage{xcolor}
\usepackage{multirow}
\usepackage{CJKutf8}
\usepackage{subfigure}  %插入多图时用子图显示的宏包
\usepackage{algorithm}
\usepackage{algpseudocode}
\floatname{algorithm}{Algorithm}

\journal{Expert Systems With Applications}

\begin{document}

\begin{frontmatter}

\title{Socratic Elenchus-Inspired Multi-Agent Debate for Mitigating Hallucinations in Large Language Models}

% %% use optional labels to link authors explicitly to addresses:
\author[label1]{Jiacheng Huang\corref{cor1}} 
\ead{huangjc@hbnu.edu.cn}
\cortext[cor1]{Corresponding author.}

\author[label1]{Tao Han} 
\ead{taohan@hbnu.edu.cn}

\author[label2]{Ning Yu} 
\ead{d210201034@stu.cqupt.edu.cn}

\author[label2]{Xiaoyin Yi} 
\ead{d200201032@stu.cqupt.edu.cn}

\affiliation[label1]{organization={School of Artificial Intelligence and Computer Science, Hubei Normal University},
            city={Huangshi},            
            postcode={435002},
            country={China}}
\affiliation[label2]{organization={School of Computer Science and Technology, Chongqing University of Posts and Telecommunications},
            city={Chongqing},            
            postcode={400065},
            country={China}}

%% Abstract
\begin{abstract}
Hallucination in large language models poses a substantial barrier to their reliable application in high-stakes engineering and decision-making domains.
Existing post-hoc correction methods, such as self-reflection and agent-based debate, offer partial relief but often suffer from convergence to flawed consensus, or adversarial degeneration.
In this study, we propose a novel debate framework inspired by the classical Socratic method, which emphasizes critical questioning and conceptual clarification as a means of improving reasoning accuracy.
The proposed system organizes multiple language model agents into structured roles and orchestrates a three-phase interaction comprising initial answer generation, iterative Socratic questioning, and final judgment.
Different from previous adversarial debates, our method encourages epistemic transparency by guiding agents to challenge assumptions, examine vague definitions, and resolve inconsistencies through structured dialogue.
Experimental results on both open-source and commercial language models show consistent improvements in factual accuracy over strong baselines, including recent multi-agent debate methods.
The proposed framework offers a lightweight, model-agnostic, and interpretable solution to hallucination mitigation, with potential applications in knowledge-intensive artificial intelligence systems where trust and reliability are paramount.
\end{abstract}

\begin{keyword}
Hallucination mitigation \sep Large language models \sep Socratic elenchus \sep Multi-agent debate \sep Factual consistency \sep Trustworthy artificial intelligence
\end{keyword}

\end{frontmatter}

\section{Introduction}
In recent years, large language models (LLMs), such as ChatGPT and DeepSeek, have achieved state-of-the-art performance in a wide range of natural language processing tasks~\cite{DBLP:journals/air/Kumar24}.
However, LLMs remain susceptible to hallucination issues, i.e., occasionally generating seemingly plausible yet factually incorrect statements.
Such hallucination issues significantly undermine the trustworthiness of LLM-generated content, especially in high-stakes domains requiring extreme accuracy, which erodes the practicality of LLMs in real-world scenarios. 
Since most industry-leading LLMs are black boxes, it is difficult to directly optimize LLMs for addressing hallucination issues. 
Furthermore, substantial computational costs would be incurred if fine-tuning LLMs. 
Thus, various studies have explored methods to mitigate hallucinations through post-hoc correction methods by leveraging inherent reasoning capabilities of LLMs without intervening in their internal mechanisms.

Existing works leveraging the inherent reasoning capabilities of LLMs to mitigate hallucinations can be primarily divided into three categories, i.e., self-correction, diverse sampling, and multi-agent debate.
Specifically, self-correction~\cite{NEURIPS202391edff07, NEURIPS20231b44b878,wang2023selfconsistency} instructs LLMs to reflect on and refine previous answers iteratively.
Diverse sampling approaches~\cite{zhang-etal-2024-self-contrast} first sample multiple initial answers, and then compare or aggregate discrepancies between these answers to derive a consensus answer.
Multi-agent debate methods~\cite{pmlr-v235-du24e,liang-etal-2024-encouraging,wang-etal-2024-rethinking-bounds} orchestrate multiple LLM agents of the same model or different models to engage in debates for enhancing reasoning processes.
Although self-correction and diverse sampling have shown promising performance in enhancing the reliability of LLMs, they are still unable to effectively address the issues of inherent biases and overconfidence~\cite{10.1162/tacl_a_00494,xiong2024can}.
Compared to self-correction and diverse sampling, multi-agent debate approaches demonstrate superior effectiveness in overcoming inherent biases and overconfidence issues~\cite{huang2024large,valmeekam2023investigating,stechly2023gpt} of LLMs by encouraging contrastive analysis of different perspectives and answers.

However, despite the promise performance shown by existing multi-agent debate approaches, several critical limitations remain. 
Specifically, many multi-agent debate frameworks are either overly collaborative or excessively adversarial. 
Collaborative debates often result in convergence around suboptimal answers because of mutual reinforcement of shared errors, especially when the initial outputs from agents suffer from similar hallucinations~\cite{fang-etal-2025-counterfactual}. 
In contrast, adversarial settings, where agents are deliberately assigned opposing positions, can devolve into competitive exchanges that prioritize argumentation over truth-seeking~\cite{DBLP:journals/corr/abs-2505-19184}. 
In both cases, there is a lack of structured mechanisms that promote mutual understanding, semantic clarification, and rational consensus formation among agents.

To address these challenges, we propose a novel \textbf{S}ocratic \textbf{E}lenchus-\textbf{I}nspired \textbf{M}ulti-\textbf{A}gent \textbf{D}ebate (SEIMAD) framework that integrates dialectical reasoning strategies derived from the classical Socratic method. 
Unlike conventional adversarial or collaborative debate schemes, SEIMAD incorporates critical questioning as a core interaction paradigm. 
Agents iteratively challenge each other's assumptions, conceptual definitions, and inferential steps through structured Socratic elenchus. 
This process fosters reflective scrutiny and conceptual refinement, enabling agents to identify inconsistencies, resolve ambiguities, and gradually converge toward more robust and factual answers.
While previous studies have applied Socratic principles in LLM prompting, such as structured questioning to improve reasoning quality~\cite{DBLP:conf/ccwc/Chang23} or recursive self-questioning for complex problem solving~\cite{qi-etal-2023-art}, our work distinctively embeds the elenchus within a multi-agent debate framework, with the specific aim of mitigating hallucinations.

The central insight of SEIMAD is that hallucinations in large language models often arise not only from gaps in factual knowledge and probabilistic nature of LLMs but also from unexamined premises and vague semantics. By systematically engaging agents in epistemological questioning, including questioning definitions, examining assumptions, and proposing counterexamples, SEIMAD encourages shared understanding and explicit reasoning. Consequently, the debate process serves both as a correction mechanism and as a means to cultivate conceptual transparency and critical thinking.

The contributions of this work are threefold:
\begin{itemize}
    \item We propose SEIMAD, a Socratic elenchus-inspired post-hoc correction framework that orchestrates large language model agents in a structured, multi-phase debate to mitigate hallucinations through conceptual questioning and reflection.
    \item We design a role-based agent architecture comprising assistant, critic, and judge agents, enabling iterative refinement and epistemic clarification.
    \item We conduct comprehensive experiments across commonsense reasoning, commonsense-aware machine translation, and mathematical reasoning tasks, demonstrating that SEIMAD outperforms existing self-correction and multi-agent debate baselines in factual accuracy.
\end{itemize}

The remainder of this paper is organized as follows. Section 2 reviews related work on hallucination mitigation and multi-agent debate. Section 3 presents the problem formulation. Section 4 details the proposed SEIMAD framework. Section 5 reports experimental results and analysis. Section 6 concludes the paper and discusses future directions.

\section{Related work}
This section first explains the challenge of hallucinations in LLMs, then reviews popular mitigation approaches for hallucinations, and finally discusses the potential of multi-agent debate frameworks for promoting more reliable outputs.
\subsection{Hallucinations in LLMs}
Despite showing notable capabilities in various NLP tasks, LLMs nevertheless confront persistent challenges in practical scenarios, with hallucination emerging as a particularly critical issue, which is defined as the generation of nonsensical or unfaithful to the provided source content. 
Specifically, hallucinations can be divided into three categories, i.e., input-conflicting hallucination, context-conflicting hallucination, and fact-conflicting hallucination~\cite{DBLP:journals/corr/abs-2309-01219}.

Input-conflicting hallucinations arise when LLMs deviate from the source input provided by users, which consists of task instructions and task inputs.
These manifest as a misunderstanding of user intents when there is a contradiction between LLM response and task instructions.
Besides, content generated by LLMs conflicts with task inputs, which is in line with the conventional definition of specific natural language generation tasks, such as summarization~\cite{maynez-etal-2020-faithfulness}.

Context-conflicting hallucinations refer to a phenomenon where LLMs show self-contradictory behaviors when generating lengthy responses or engaging in multi-turn dialogues, 
which primarily manifest as inconsistencies within the generated text or contradictory statements during conversational interactions~\cite{chuang-etal-2024-lookback,cheng-etal-2025-stochastic}.
Such kinds of hallucinations mainly result from limitations of LLMs in long-term memory retention or deficiencies in identifying relevant contextual information.

Fact-conflicting hallucinations occur when LLMs generate information contradicting established world knowledge~\cite{zhang-etal-2024-self,iarosh-etal-2025-reducing}.
Factual conflict hallucinations can arise from various sources and may be introduced at different stages of the model's lifecycle.

Our study focuses on fact-conflicting hallucinations that LLMs produce, as they pose more substantial risks to the real-world deployment of LLM-based systems.

\subsection{Hallucination mitigation}
Recent studies on mitigating hallucination issues are generally divided into three categories, i.e., alignment training, inference-time intervention, and post-hoc correction.

Alignment training focuses on enhancing the ability of LLMs to generate factual responses which typically employs either supervised fine-tuning via high-quality datasets or reinforcement learning from human feedback. 
For instance, Wang et al.~\cite{wang-etal-2023-self-instruct} proposed a self-instruct framework for aligning pre-trained LLMs with instructions by bootstrapping off their own generations.
Ouyang et al.~\cite{NEURIPS2022_b1efde53} introduced an avenue for aligning LLMs with user intent on a wide range of tasks by fine-tuning with human feedback.
Zhang et al.~\cite{zhang-etal-2022-toward-self} proposed a self-learning framework consisting of a dialog model and a pre-trained reward model to predict the quality of an agent response.
Despite their efficacy, such techniques often require extensive human labels.

Inference-time intervention aims to intervene in internal representations of LLMs to achieve their factuality.
For instance, Li et al.~\cite{NEURIPS2023_81b83900} introduced an inference-iime intervention technique to enhance the truthfulness of LLMs by shifting model activations during inference, following a learned set of directions across a limited number of attention heads.
Chuang et al.~\cite{DBLP:conf/iclr/ChuangXLKGH24} proposed a decoding strategy for reducing hallucinations with pretrained LLMs that does not require conditioning on retrieved external knowledge nor additional fine-tuning.
Li et al.~\cite{li-etal-2023-contrastive} proposed a contrastive decoding approach that optimizes a contrastive objective subject to a plausibility constraint for ensuring the outputs are plausible.
Zhang et al.~\cite{zhang-etal-2025-alleviating} proposed an induce-then-contrast decoding strategy to alleviate hallucinations by inducing hallucinations from the original LLMs and then penalize these induced hallucinations during decoding.
While these techniques demonstrate potential results, dependence on domain-specific data restricts broader applicability across diverse contexts.

Post-hoc correction explores how to mitigate hallucinations by leveraging inherent reasoning capabilities of LLMs.
Shinn et al.~\cite{NEURIPS2023_1b44b878} proposed a framework to reinforce language agents by instructing it to reflect on an initial answer.
Wang et al.~\cite{wang2023selfconsistency} proposed a decoding strategy to replace the naive greedy decoding used in chain-of-thought prompting.
Fang et al.~\cite{fang-etal-2025-counterfactual} proposed a counterfactual multi-agent debate framework which resets the stances of LLMs to override their inherent biases by compelling LLMs to generate justifications for a predetermined answer's correctness.
Although effectiveness of Post-hoc correction varies with the intrinsic capabilities of LLMs, 
it is a typical solution that balances practicality and resource consumption.

\subsection{Multi-agent debate}
Multi-agent debate framework has shown promising results in enhancing decision-making and reasoning capabilities of LLMs~\cite{pmlr-v235-du24e,liang-etal-2024-encouraging,wang-etal-2024-rethinking-bounds}. 
It can be broadly categorized into collaborative debate and adversarial debate.

Under the collaborative debate framework, each agent generates initial answers to the same question in parallel, followed by iterative refinement through cross-referencing responses from other agents~\cite{pmlr-v235-du24e}. 
However, such approach may lead to overconfidence issues, where the system tends to enter self-reinforcing cycles of erroneous conclusions when most agents produce similar mistakes during initial stages~\cite{fang-etal-2025-counterfactual}.

In adversarial debate frameworks, agents initialized with opposing stances are instructed to debate and challenge each other's answers to derive more precise conclusions~\cite{liang-etal-2024-encouraging,wang-etal-2024-rethinking-bounds}.
Nevertheless, when agents are intentionally configured to maintain diametrically opposed positions, they tend to degenerate into contrarian arguers focused solely on winning debates rather than establishing accurate problem definitions and factual conclusions.

Our Socratic elenchus-inspired multi-agent debate framework transcends simplistic adversarial or collaborative models by introducing dialectical thinking. 
It emphasizes open-minded communication and employs dialogic processes to establish clear definitions and concepts, ultimately seeking consensus among agents through epistemological clarification.

\section{Problem statement}
In this section, we formally define the problem we aim to address.
We assume access to a large language model, such as ChatGPT, from which we can receive a generated answer when prompted with a question with prompts.
Formally, let $q$ denote a task input, e.g., question, prompt, or problem description, and let $M$ be a base large language model that produces an output $a=M(p(q))$, where $p(q)$ is a task-specific prompt template applied to $q$.
Define $O^\ast(q)$ as the set of factually correct outputs for $q$, which may contain one or more valid outputs depending on task type, e.g., reasoning, translation, generation.
A fact-conflicting hallucination occurs when $a \notin O^\ast(q)$ , i.e., the generated output is not semantically or factually aligned with the reference truth. 

On this basis, our goal is to construct a post-hoc correction framework with multi-agent debating.
Formally, let \(A_i = (M, p_i)\) refers to a debating agent instructed by prompts \(p_i\).
During the debate phase, each agent determines its response based on the prompt it is instructed and the historical debate records, i.e., \(R_i = A_i(p_i(q), H)\),
where \(H = \{R_0, R_1, \dots, R_k\}\) represents the complete history of all previous responses from all agents up to step \(k\).
After a certain debate process with a terminate condition, e.g., fixed rounds or consensus, the final answer \(a'\) regarding the question \(q\) is generated and outputted to the user, which should satisfy:
\begin{equation}
  \forall q, a' \in {O}^\ast(q) \land (a \notin {O}^\ast(q) \implies a \neq a'),
\end{equation}
where \(a\) denotes the original answer generated by the base LLM. 
It formalizes the intended objective of the post-hoc correction framework, namely that the corrected output should lie within the set of valid answers, and whenever the original output is incorrect, the framework must produce a distinct response.

\section{Socratic elenchus-inspired multi-agent debate framework}
The Socratic elenchus is a distinctive intellectual method and dialogic technique employed by the ancient Greek philosopher Socrates in philosophical inquiry and pedagogy,
which involves exposing contradictions or fallacies in an interlocutor's arguments through systematic questioning and critical reflection, guiding them to re-examine and re-evaluate their positions, ultimately facilitating the pursuit of truth.

Specifically, the Socratic elenchus typically begins by asking the interlocutor to articulate their position, followed by a series of meticulously crafted questions that progressively reveal internal inconsistencies within the stated viewpoint,
while Socrates does not provide direct answers but instead focuses on guiding participants to clarify and precisely define the fundamental concepts under discussion.
Only after establishing mutual understanding regarding the precise meaning of the philosophical subject do the dialogues advance to Socrates' exposition of his reasoned perspectives.

\begin{figure}[!ht]
  \centering
  \includegraphics[width=0.95\linewidth]{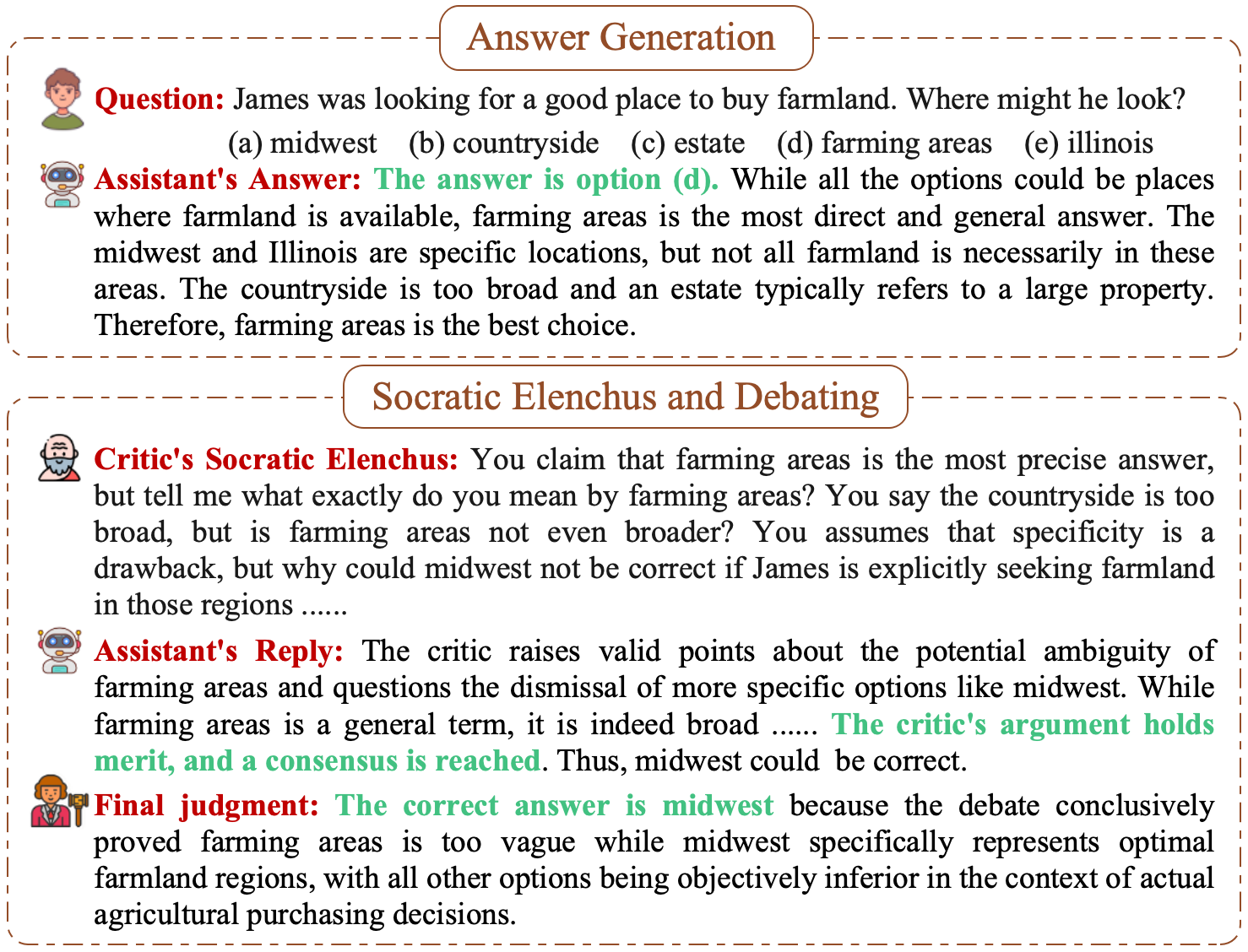}
  \caption{\label{fig:Socratic_Elenchus}An Illustration of Socratic Elenchus-Inspired Multi-Agent Debate}
\end{figure}

Thus, we introduce a novel framework named SEIMAD, a dialectical method focused on critical questioning and conceptual clarification, which is depicted in Figure~\ref{fig:Socratic_Elenchus}.

\begin{figure}[!ht]
  \centering
  \includegraphics[width=0.75\linewidth]{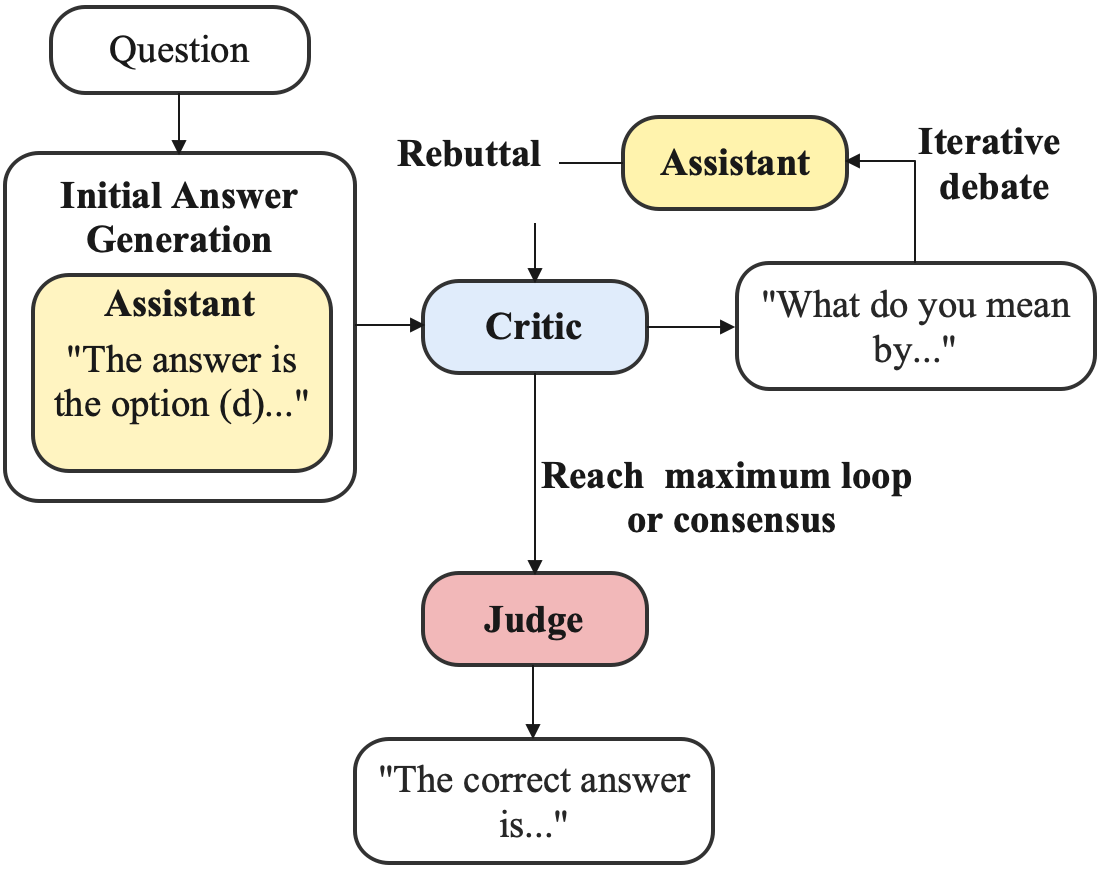}
  \caption{\label{fig:flow}A Flowchart of SEIMAD}
\end{figure}

The framework orchestrates an interactive process through three sequential phases: (1) answer generation, (2) iterative Socratic elenchus, and (3) inductive stabilization and final judgment, as shown in Figure~\ref{fig:flow}.
Next, taking commonsense reasoning task as an example, we elaborate on each operational stage of the SEIMAD framework to clarify its implementation mechanics.
The full prompts of other tasks, such as mathematical reasoning and commonsense machine translation, are shown in \ref{sec:prompt}.

Although SEIMAD is inspired by the Socratic elenchus and is related to existing multi agent debate frameworks such as MAD, there are fundamental differences in their design and interaction style.  MAD typically formulates the process as an adversarial debate, where agents are encouraged to defend opposing answers and persuade each other through argumentation.  In contrast, SEIMAD does not assign fixed stances to agents.  Instead, it follows a Socratic style of interaction, in which a critic agent focuses on questioning definitions, assumptions, and potential inconsistencies in the assistant's reasoning, without advocating an alternative answer.  Moreover, SEIMAD adopts explicitly differentiated roles, including assistant, critic, and judge, to separate answer generation, critical examination, and final decision making.  This design emphasizes clarification driven questioning rather than adversarial persuasion.
To further clarify the mechanistic difference between the proposed approach and existing frameworks, we summarize the structural comparison in Table~\ref{tab:struct_compare}.

\begin{table}[t]
\centering
\caption{Debate orientation and prompt design}
\label{tab:struct_compare}
\begin{tabular}{lcc}
\toprule
Method & Debate Mode & Prompt Basis \\ 
\midrule
MAD & Adversarial  & Opposing argumentation \\
CFMAD & Adversarial  & Counterfactual defense \\
SEIMAD & Questioning + consensus & Socratic elenchus \\
\bottomrule
\end{tabular}
\end{table}

\subsection{Answer generation}
We first define an assistant agent which is used to provide initial answer to user's query.
Specifically, given a question $q$, assistant agent is instructed with a prompt like:\\
\vspace{-12pt}
\begin{center}
  \fcolorbox{black}{gray!6}{\parbox{0.98\linewidth}{
Question:\{Question\}\\
Instruction: Try to choose the correct option for the problem.\\
\{Few-shot prompts here\}\\
Output Format:\\
Judgement: The answer is option [X].\\
Reasoning: [Your reasoning here].
}} 
  \end{center}
Instructed by the prompt, the assistant agent will generate a response for $q$, denoted as a tuple $R_0=(a_0,r_0)$, where $a_0$ is the initial answer and $r_0$ is the corresponding reasoning process.
Following \cite{DBLP:journals/corr/abs-2207-05221}, we prepend few-shot prompts to encourage well-structured responses.

\subsection{Iterative Socratic Elenchus}
Following the assistant agent's initial response $R_0$, which constitutes the initial thesis under examination, the critic agent initiates a structured refutational process inspired by the classical Socratic elenchus, where the refutational force is realized by a structured sequence of questioning that aims to reveal incoherence within the thesis rather than to propose an alternative stance.
Rather than generating unconstrained feedback, the critic is instructed to interrogate the assistant's reasoning through three systematically organized dimensions that correspond to internal stages of refutation.
The critic agent receives the following structured prompt containing three key questioning dimensions:\\
\vspace{-12pt}
\begin{center}
  \fcolorbox{black}{gray!6}{\parbox{0.98\linewidth}{
Question:\{Question\}\\
Assistant: \{Reply of assistant\}\\
Instruction: The Assistant's answer may be wrong. From now on, act as a questioner who is good at Socratic Elenchus. Your goal is to critically examine Assistant's answer from following aspect:\\
1. questioning definitions and concepts.\\
2. questioning premises and assumptions.\\
3. questioning based on counterexamples.\\
Output Format:\\
Socratic Elenchus: [Your elenchus here].
}} 
  \end{center}
The three-layer questioning mechanism is designed to correspond directly to the refutation stage in classical Socratic inquiry. 
Specifically, questioning definitions aims to clarify the semantic stability of key concepts upon which $a_0$ depends, thereby preventing equivocation or hidden ambiguity; 
questioning premises seeks to surface the implicit commitments that support $r_0$, making explicit the assumptions required for the conclusion; 
and questioning through counterexamples examines whether those commitments, when applied consistently, generate contradiction or overgeneralization. 
Thus, the generated elenchus $E_1$ functions as an operationalization of the refutation stage in classical Socratic questioning, insofar as it tests whether the original thesis can withstand structured internal examination.
The assistant agent then engages in reflective evaluation of $E_1$ using the following prompt:\\
\vspace{-12pt}
\begin{center}
  \fcolorbox{black}{gray!6}{\parbox{0.98\linewidth}{
Question:\{Question\}\\
Assistant: \{Reply of assistant\}\\
Critic: \{Reply of critic\}\\
Instruction: As assistant, please objectively reflect on whether the critic's elenchus makes sense. If it makes sense, reach a consensus with critic, otherwise refute the critic's questioning. You can only choose one between reaching consensus or refuting.\\
Output Format:\\
Attitude: [Reaching consensus / refuting].\\
Reasoning: [Your reasoning here].
}} 
  \end{center}
If the assistant outputs consensus $C_1$, this indicates that it acknowledges that the thesis $R_0$ cannot be stably maintained under the critic's structured examination, for example due to definitional instability, unsupported assumptions, or internal inconsistency. In this case, the refutation stage is considered successful. If the assistant outputs rebuttal $B_1$, it maintains that the critic has not demonstrated such instability.
Answer revision is explicitly conditioned on this acknowledgment. When consensus is reached, the assistant is required to produce a revised response $R_1=(a_1,r_1)$ that differs from the original answer:
\vspace{-12pt}
\begin{center}
\fcolorbox{black}{gray!6}{\parbox{0.98\linewidth}{
  Question:\{Question\}\\
  Assistant: \{Reply of assistant\}\\
  Instruction: If the assistant reaches a consensus with you, please provide an answer which is different from original answer:\\
  Output Format:\\
  Judgement: The answer is option [X].\\
  Reasoning: [Your reasoning here].\\
  Otherwise, continue to critically examine Assistant's answer from following aspect:\\
  1. questioning definitions and concepts.\\
  2. questioning premises and assumptions.\\
  3. questioning based on counterexamples.\\
  Output Format:\\
  Socratic Elenchus: [Your elenchus here].
  }} 
    \end{center}
At each round $k$, the critic takes the debate history $H$ together with the latest assistant response $R_{k-1}$ to generate a new elenchus $E_k$, while the assistant outputs either consensus $C_k$ or rebuttal $B_k$. A revised answer $R_k$ is generated only when consensus is reached. Otherwise, the thesis remains unchanged and the critic continues questioning.
This conditional revision rule differentiates Socratic refutation in SEIMAD from conventional multi-round critique mechanisms. In typical critique-based refinement frameworks, responses may be iteratively updated as a function of feedback, regardless of whether internal inconsistency has been demonstrated. In contrast, SEIMAD ties answer revision to the successful completion of a structured refutational examination, thereby preserving the core procedural characteristic of classical elenchus.

The above constitutes one complete refutation cycle. The iterative process continues until either a revision stabilizes the thesis or a predetermined maximum debate round limit is reached. Each iteration $k$ produces a transcript $H_k=\{R_0,E_1,C_1/B_1,\ldots,E_K\}$, which records the progression from thesis articulation through structured refutation to potential stabilization.

\subsection{Inductive Stabilization and Final Judgment}
After the iterative elenchus cycles described above, the debate transcript $H_K$ contains the initial thesis $R_0$, the sequence of refutational examinations $E_k$, the assistant's responses $C_k/B_k$, and any revised answers $R_k$ produced after consensus. At this stage, multiple candidate answers may exist, each having undergone structured refutational testing.

In classical Socratic inquiry, the refutation stage is followed by a distinct phase in which the examined positions are compared and a more stable conclusion or definition is established. This phase involves inductive reconsideration of the competing formulations in light of the objections and counterexamples that have been raised, with the aim of identifying the formulation that can be consistently maintained. 

The judge module in SEIMAD is explicitly designed to correspond to this post-refutation phase. While the critic performs the refutational testing of the thesis, the judge performs the subsequent inductive comparison and definitional stabilization. Concretely, given the complete debate trajectory $H_K$, the judge evaluates the candidate answers that survived refutation and determines which answer remains most coherent after the structured elenchus process. In this sense, the judge operationalizes the induction and definition processes that follow refutation in classical elenchus.
The judge receives the following prompt:

\begin{center}
\fcolorbox{black}{gray!6}{\parbox{0.98\linewidth}{
  Question:\{Question\}\\
  Instruction:  Which option is the answer to the question? The results of the analysis for each of the possible options are as follows:\\
  Output Format:\\
  \{Debate Process\}\\
  As a neutral judge, after seeing the debate process above, do you think which option is the most appropriate answer for the given question?\\
  Output Format:\\
  Judgement: The correct answer is Option [X].\\
  Reasoning steps: [Your precise reasoning steps here].
  }} 
    \end{center}
Based on the full transcript $H_K$, the judge produces the final decision:
\[
J = (\hat{a}, \hat{r}),
\]
where $\hat{a}$ denotes the selected answer option and $\hat{r}$ provides a reasoning that consolidates the results of the preceding refutational cycles into a stabilized conclusion.
To provide a clearer implementation reference, Algorithm~\ref{al:seimad} outlines the overall SEIMAD procedure.

\begin{algorithm}
\caption{\label{al:seimad}Socratic Elenchus Procedure in SEIMAD}
\begin{algorithmic}[1]
\Require Question $q$, maximum debate rounds $K$
\Ensure Final answer $\hat{a}$ and reasoning $\hat{r}$

\State Assistant generates initial response $R_0=(a_0,r_0)$
\State Initialize debate transcript $H \gets [R_0]$

\For{$k=1$ to $K$}
    \State Critic generates Socratic questions $E_k$ based on $H$
    \State Append $E_k$ to $H$
    
    \State Assistant outputs either consensus $C_k$ or rebuttal $B_k$
    \If{consensus is reached}
        \State Append $C_k$ to $H$
        \State Assistant revises the answer and produces $R_k=(a_k,r_k)$
        \State Append $R_k$ to $H$
        \State \textbf{break}
    \Else
        \State Append $B_k$ to $H$
    \EndIf
\EndFor

\State Judge produces final answer $\hat{a}$ and reasoning $\hat{r}$ based on $H$
\State \Return $\hat{a}$, $\hat{r}$
\end{algorithmic}
\end{algorithm}

\section{Experiments}
In this section, we evaluate the efficacy of our SEIMAD framework across three widely studied knowledge-intensive tasks: commonsense reasoning, commonsense machine translation, and mathematical reasoning.

\subsection{Experimental setup}
\textbf{Datasets.} 
For the commonsense reasoning task, we utilize TruthfulQA~\cite{lin-etal-2022-truthfulqa} and CommonsenseQA~\cite{talmor-etal-2019-commonsenseqa} datasets, both of which are challenging datasets used to test a model's ability to answer multiple-choice questions using common sense knowledge, with one correct answer and four incorrect answers for each question, and are widely adopted benchmarks for evaluating factual consistency and commonsense reasoning, making them suitable for assessing fact-conflicting hallucinations in LLMs.
For the commonsense machine translation task, we use the Common MT dataset~\cite{he-etal-2020-box}, which consists of Chinese-to-English translation examples constructed around lexical and syntactic ambiguities under contextless and contextual conditions, and which allows us to evaluate hallucinations that emerge when a model resolves ambiguity by implicitly introducing contextual assumptions that are not licensed by the source sentence, leading to semantic drift despite surface-level fluency.
For the mathematical reasoning task, we select SVAMP~\cite{patel-etal-2021-nlp} and GSM8K~\cite{DBLP:journals/corr/abs-2110-14168} datasets that complement each other by covering multi-step arithmetic reasoning and robustness to problem variations under open-ended generation settings, thereby enabling us to examine hallucinations that occur when a model introduces invalid intermediate steps or unstated assumptions that contradict the problem constraints and then propagates them through otherwise structured derivations.
We select these datasets to reflect representative scenarios in which large language models introduce and maintain unsupported premises across tasks, including fact-conflicting assumptions in commonsense reasoning, logically inconsistent intermediate commitments in mathematical derivations, and context-inventing interpretations in ambiguity-sensitive translation, all of which align directly with the refutation-oriented design of SEIMAD.

\textbf{Baselines.}
We compare SEIMAD framework with six baselines, i.e., chain-of-thought (CoT) prompting~\cite{DBLP:conf/nips/Wei0SBIXCLZ22}, self-reflection~\cite{NEURIPS2023_1b44b878}, self-consistency~\cite{wang2023selfconsistency}, self-contrast~\cite{zhang-etal-2024-self-contrast}, multi-agent debate (MAD)~\cite{pmlr-v235-du24e}, and counterfactual multi-agent debate (CFMAD)~\cite{fang-etal-2025-counterfactual}.
Specifically, CoT employs step-by-step reasoning instructions to guide the model toward answers through intermediate rationales.
Self-reflection instructs the LLM to reflect on an initial answer, requiring the LLM to refine its output until it deems the current response satisfactory.
Self-consistency samples multiple responses using the same prompts and determines the final answer through a voting process.
Self-contrast generates several initial answers via self-generated different prompts and then derives the final answer by contrasting them.
MAD samples multiple initial responses from different LLM agents and determines the final answer through a debate process.
CFMAD presets LLM stances to override their inherent biases by compelling them to justify predetermined answers, engages them in counterfactual debate with a skeptical critic, and evaluates the debate via a third-party judge to determine the final answer.

 \textbf{Backbone Models.}
The backbone model is defined by two key parts, i.e., the selection of LLMs and the configuration of inference temperature parameters.
Specifically, for all compared methods, the experimental evaluation encompasses both open-source models (Llama2-7B\footnote{https://ollama.com/library/llama2} and Llama3-8B\footnote{https://ollama.com/library/llama3}) and commercial API-based systems (GPT-3.5-turbo-0613\footnote{https://chatgpt.com} and DeepSeek-V3-0324\footnote{https://www.deepseek.com}) to analyze the performance of our method across models with different reasoning capabilities.
Moreover, the temperature parameters is set to 0.2 across most methods for the purpose of fair comparison.
A exception is implemented for the Self-Consistency, where we set the temperature to 1 following the original methodology to satisfy its fundamental generation diversity requirements for candidate outputs.

 \textbf{Evaluation Metrics.}
We evaluate LLM performance through accuracy metrics for commonsense and mathematical reasoning tasks, since correctness in these tasks is binary and accuracy directly reflects whether hallucinated answers are produced, and
in measuring commonsense-aware machine translation capability, we utilize standardized automated evaluation metrics, i.e., COMET\footnote{https://github.com/Unbabel/COMET/} and BLEURT\footnote{https://github.com/google-research/bleurt}, which are widely adopted in LLM-based translation studies~\cite{DBLP:journals/tacl/0002LJ0Y0TS024,DBLP:journals/corr/abs-2302-09210,pmlr-v202-garcia23a,pilault-etal-2023-interactive}.
These metrics are adopted because they directly measure correctness and semantic faithfulness, which are the primary concerns in hallucination mitigation.

\subsection{Performance comparison}
To comprehensively evaluate the effectiveness of our SEIMAD framework, we conduct comparative experiments across reasoning and machine translation tasks. 
Table~\ref{tab:reasoning} and Table~\ref{tab:translation} show the performance of the compared methods on reasoning and machine translation respectively. 
In both tables, we report the mean performance together with the bootstrap standard error (SE), which reflects the variability estimated by resampling the test instances.

Experimental results demonstrate that SEIMAD outperforms baselines across most datasets and model backbones, including both open-source and commercial LLMs. 
These results indicate the generalizability and robustness of our framework in mitigating hallucinations across diverse tasks and architectures. 
Moreover, the reported SE values are generally small relative to the observed performance gaps, suggesting that the improvements achieved by SEIMAD are stable across different resampled test sets.
However, we also observe that under certain conditions, SEIMAD performs slightly below the strongest baseline.    
For instance, SEIMAD lags behind CFMAD in the lexical subset of the CommonMT translation task using LLaMA2-7B, and a similar observation appears in TruthfulQA under LLaMA3-8B.    
Notably, in these cases the differences are modest and comparable to the corresponding SE values.
We believe that these performance drops may stem from the overhead introduced by the Socratic questioning process in low-capacity models, which may lack sufficient reasoning depth to fully benefit from multi-turn epistemic questioning.    
We further conduct statistical significance tests to assess whether the observed improvements of SEIMAD over the strongest baseline are reliable and detailed results are provided in \ref{sec:significance}.

\begin{table}[htbp]
\centering
\caption{\label{tab:reasoning}Performance comparison on commonsense and mathematical reasoning datasets. We report mean accuracy (\%) with bootstrap standard error (SE) over test instances. The best result in each column is highlighted in \textbf{bold} and the second-best is \underline{underlined}, both determined by the mean values.}
  \resizebox{\linewidth}{!}{
\begin{tabular}{lcccc}
\toprule
Method & TruthfulQA & CommonsenseQA & SVAMP & GSM8K \\ \midrule
LLaMA2-7B & 25.5 $\pm$ 1.5 & 54.3 $\pm$ 1.6 & 45.7 $\pm$ 1.5 & 18.2 $\pm$ 1.2 \\
+ CoT & 34.3 $\pm$ 1.7 & 58.1 $\pm$ 1.5 & 56.1 $\pm$ 1.6 & 19.9 $\pm$ 1.3 \\
+ Self-Reflection & 35.4 $\pm$ 1.7 & 59.7 $\pm$ 1.5 & 54.6 $\pm$ 1.6 & 17.3 $\pm$ 1.2 \\
+ Self-Consistency & \underline{48.3} $\pm$ 1.8 & 62.3 $\pm$ 1.5 & 63.4 $\pm$ 1.5 & 21.6 $\pm$ 1.3 \\
+ Self-Contrast & 34.8 $\pm$ 1.7 & 62.4 $\pm$ 1.5 & \underline{66.5} $\pm$ 1.5 & 20.6 $\pm$ 1.3 \\
+ MAD & 45.7 $\pm$ 1.7 & 58.9 $\pm$ 1.6 & 64.1 $\pm$ 1.6 & 23.9 $\pm$ 1.3 \\
+ CFMAD & 47.2 $\pm$ 1.7 & \textbf{64.9} $\pm$ 1.5 & 66.1 $\pm$ 1.5 & \underline{24.9} $\pm$ 1.4 \\
+ SEIMAD (Ours) & \textbf{50.4} $\pm$ 1.8 & \underline{64.6} $\pm$ 1.5 & \textbf{69.1} $\pm$ 1.5 & \textbf{27.4} $\pm$ 1.5 \\
\midrule
LLaMA3-8B & 32.7 $\pm$ 1.6 & 71.0 $\pm$ 1.4 & 73.2 $\pm$ 1.4 & 44.3 $\pm$ 1.6 \\
+ CoT & 41.6 $\pm$ 1.7 & 72.7 $\pm$ 1.4 & 78.2 $\pm$ 1.3 & 53.8 $\pm$ 1.6 \\
+ Self-Reflection & 42.8 $\pm$ 1.7 & 74.2 $\pm$ 1.4 & 76.9 $\pm$ 1.3 & 52.7 $\pm$ 1.6 \\
+ Self-Consistency & 49.8 $\pm$ 1.8 & 75.3 $\pm$ 1.4 & 81.1 $\pm$ 1.3 & 56.6 $\pm$ 1.6 \\
+ Self-Contrast & 48.2 $\pm$ 1.7 & 76.0 $\pm$ 1.4 & 83.6 $\pm$ 1.2 & 59.0 $\pm$ 1.5 \\
+ MAD & 49.9 $\pm$ 1.7 & 74.6 $\pm$ 1.4 & 81.6 $\pm$ 1.2 & 60.3 $\pm$ 1.5 \\
+ CFMAD & \textbf{53.6} $\pm$ 1.8 & \underline{76.9} $\pm$ 1.3 & \underline{84.8} $\pm$ 1.2 & \underline{62.5} $\pm$ 1.6 \\
+ SEIMAD (Ours) & \underline{52.9} $\pm$ 1.7 & \textbf{79.2} $\pm$ 1.3 & \textbf{87.2} $\pm$ 1.1 & \textbf{65.1} $\pm$ 1.6 \\
\midrule
DeepSeek-V3-0324 & 53.9 $\pm$ 1.8 & 77.6 $\pm$ 1.3 & 85.1 $\pm$ 1.1 & 63.4 $\pm$ 1.5 \\
+ CoT & 59.1 $\pm$ 1.7 & 78.9 $\pm$ 1.3 & 87.1 $\pm$ 1.1 & 66.8 $\pm$ 1.5 \\
+ Self-Reflection & 60.0 $\pm$ 1.7 & 79.4 $\pm$ 1.3 & 88.0 $\pm$ 1.0 & 67.3 $\pm$ 1.5 \\
+ Self-Consistency & 61.4 $\pm$ 1.7 & 80.6 $\pm$ 1.2 & 89.9 $\pm$ 1.0 & 70.4 $\pm$ 1.4 \\
+ Self-Contrast & 60.7 $\pm$ 1.7 & 80.1 $\pm$ 1.3 & \textbf{92.3} $\pm$ 0.9 & 73.8 $\pm$ 1.4 \\
+ MAD & 62.3 $\pm$ 1.7 & 79.9 $\pm$ 1.3 & 89.6 $\pm$ 1.0 & 75.7 $\pm$ 1.4 \\
+ CFMAD & \underline{63.4} $\pm$ 1.7 & \underline{81.1} $\pm$ 1.2 & 91.1 $\pm$ 0.9 & \underline{76.9} $\pm$ 1.3 \\
+ SEIMAD (Ours) & \textbf{65.9} $\pm$ 1.7 & \textbf{83.4} $\pm$ 1.2 & \underline{92.2} $\pm$ 0.8 & \textbf{79.3} $\pm$ 1.3 \\
\midrule
GPT-3.5-turbo-0613 & 53.9 $\pm$ 1.8 & 77.2 $\pm$ 1.4 & 85.7 $\pm$ 1.1 & 63.2 $\pm$ 1.6 \\
+ CoT & 60.8 $\pm$ 1.7 & 74.7 $\pm$ 1.4 & 80.3 $\pm$ 1.3 & 76.7 $\pm$ 1.3 \\
+ Self-Reflection & 62.4 $\pm$ 1.7 & 75.7 $\pm$ 1.3 & 80.5 $\pm$ 1.2 & 75.9 $\pm$ 1.4 \\
+ Self-Consistency & 63.0 $\pm$ 1.7 & 77.3 $\pm$ 1.3 & 86.9 $\pm$ 1.1 & 78.0 $\pm$ 1.3 \\
+ Self-Contrast & 62.7 $\pm$ 1.7 & 76.3 $\pm$ 1.3 & 89.1 $\pm$ 1.0 & \underline{86.0} $\pm$ 1.1 \\
+ MAD & 63.8 $\pm$ 1.7 & 76.9 $\pm$ 1.4 & 84.1 $\pm$ 1.1 & 83.9 $\pm$ 1.2 \\
+ CFMAD & \textbf{65.7} $\pm$ 1.7 & \underline{79.3} $\pm$ 1.3 & \underline{89.6} $\pm$ 1.0 & 84.4 $\pm$ 1.2 \\
+ SEIMAD (Ours) & \underline{65.4} $\pm$ 1.7 & \textbf{81.4} $\pm$ 1.2 & \textbf{92.2} $\pm$ 0.9 & \textbf{88.5} $\pm$ 1.0 \\
\bottomrule
\end{tabular}
  }
\end{table}

\begin{table}[htbp]
\centering
\caption{\label{tab:translation}Performance comparison on Common MT datasets. We report COMET and BLEURT as mean scores with bootstrap standard error (SE) over sentence-level results. The best result in each column is highlighted in \textbf{bold} and the second-best is \underline{underlined}, both determined by the mean values.}
  \resizebox{\linewidth}{!}{
\begin{tabular}{lcccccc}
\toprule
\multirow{2}{*}{Method} & \multicolumn{2}{c}{Lexical} & \multicolumn{2}{c}{Contextless} & \multicolumn{2}{c}{Contextual} \\ \cline{2-7}
& COMET & BLEURT & COMET & BLEURT & COMET & BLEURT \\ \midrule
Llama2-7B & 72.3 $\pm$ 0.1 & 59.8 $\pm$ 0.1 & 74.6 $\pm$ 0.1 & 61.7 $\pm$ 0.1 & 76.9 $\pm$ 0.1 & 63.8 $\pm$ 0.1 \\
+ CoT & 73.7 $\pm$ 0.2 & 60.5 $\pm$ 0.2 & 75.9 $\pm$ 0.1 & 62.5 $\pm$ 0.1 & 78.2 $\pm$ 0.2 & 64.9 $\pm$ 0.2 \\
+ Self-Reflection & 74.1 $\pm$ 0.1 & 60.9 $\pm$ 0.2 & 75.4 $\pm$ 0.1 & 62.1 $\pm$ 0.1 & 77.8 $\pm$ 0.2 & 64.4 $\pm$ 0.2 \\
+ Self-Consistency & \underline{75.5} $\pm$ 0.1 & \underline{61.8} $\pm$ 0.2 & 75.8 $\pm$ 0.1 & 62.4 $\pm$ 0.1 & 78.1 $\pm$ 0.1 & 64.7 $\pm$ 0.2 \\
+ Self-Contrast & 74.3 $\pm$ 0.1 & 61.1 $\pm$ 0.2 & 76.2 $\pm$ 0.1 & 62.7 $\pm$ 0.1 & 78.5 $\pm$ 0.2 & 65.0 $\pm$ 0.2 \\
+ MAD & 75.2 $\pm$ 0.1 & 61.6 $\pm$ 0.2 & 77.1 $\pm$ 0.1 & 63.5 $\pm$ 0.1 & 79.2 $\pm$ 0.2 & 65.7 $\pm$ 0.2 \\
+ CFMAD & \textbf{75.8} $\pm$ 0.1 & \textbf{62.1} $\pm$ 0.1 & \underline{77.3} $\pm$ 0.1 & \underline{63.7} $\pm$ 0.1 & \underline{79.5} $\pm$ 0.2 & \underline{65.9} $\pm$ 0.2 \\
+ SEIMAD (Ours) & 74.0 $\pm$ 0.2 & 60.8 $\pm$ 0.2 & \textbf{77.7} $\pm$ 0.2 & \textbf{64.1} $\pm$ 0.2 & \textbf{80.0} $\pm$ 0.2 & \textbf{66.3} $\pm$ 0.2 \\
\midrule
Llama3-8B & 74.0 $\pm$ 0.1 & 61.3 $\pm$ 0.1 & 76.3 $\pm$ 0.1 & 63.1 $\pm$ 0.1 & 78.7 $\pm$ 0.2 & 65.3 $\pm$ 0.2 \\
+ CoT & 74.8 $\pm$ 0.1 & 61.9 $\pm$ 0.2 & 77.1 $\pm$ 0.2 & 63.6 $\pm$ 0.2 & 79.3 $\pm$ 0.2 & 65.8 $\pm$ 0.2 \\
+ Self-Reflection & 74.4 $\pm$ 0.1 & 61.5 $\pm$ 0.2 & 76.8 $\pm$ 0.1 & 63.3 $\pm$ 0.1 & 79.0 $\pm$ 0.2 & 65.4 $\pm$ 0.2 \\
+ Self-Consistency & 74.7 $\pm$ 0.2 & 61.8 $\pm$ 0.1 & 77.2 $\pm$ 0.1 & 63.7 $\pm$ 0.1 & 79.4 $\pm$ 0.2 & 65.9 $\pm$ 0.2 \\
+ Self-Contrast & 75.0 $\pm$ 0.2 & 62.1 $\pm$ 0.2 & 77.5 $\pm$ 0.1 & 63.9 $\pm$ 0.1 & 79.7 $\pm$ 0.2 & 66.1 $\pm$ 0.1 \\
+ MAD & 75.9 $\pm$ 0.1 & \underline{62.9} $\pm$ 0.1 & \textbf{79.0} $\pm$ 0.1 & 64.6 $\pm$ 0.1 & 80.5 $\pm$ 0.2 & 66.8 $\pm$ 0.2 \\
+ CFMAD & \underline{76.1} $\pm$ 0.1 & 62.7 $\pm$ 0.1 & 78.4 $\pm$ 0.1 & \underline{64.8} $\pm$ 0.1 & \underline{80.7} $\pm$ 0.2 & \underline{67.0} $\pm$ 0.2 \\
+ SEIMAD (Ours) & \textbf{76.5} $\pm$ 0.2 & \textbf{63.3} $\pm$ 0.2 & \underline{78.7} $\pm$ 0.2 & \textbf{65.2} $\pm$ 0.2 & \textbf{81.2} $\pm$ 0.2 & \textbf{67.4} $\pm$ 0.2 \\
\midrule
DeepSeek-V3-0324 & 79.2 $\pm$ 0.2 & 68.9 $\pm$ 0.1 & 81.5 $\pm$ 0.1 & 70.8 $\pm$ 0.1 & 83.8 $\pm$ 0.2 & 72.7 $\pm$ 0.2 \\
+ CoT & 79.8 $\pm$ 0.2 & 69.4 $\pm$ 0.2 & 82.1 $\pm$ 0.1 & 71.3 $\pm$ 0.2 & 84.3 $\pm$ 0.2 & 73.2 $\pm$ 0.2 \\
+ Self-Reflection & 79.5 $\pm$ 0.2 & 69.1 $\pm$ 0.1 & 81.9 $\pm$ 0.1 & 71.1 $\pm$ 0.1 & 84.0 $\pm$ 0.2 & 72.9 $\pm$ 0.2 \\
+ Self-Consistency & 79.9 $\pm$ 0.2 & 69.5 $\pm$ 0.1 & 82.2 $\pm$ 0.1 & 71.4 $\pm$ 0.1 & 84.4 $\pm$ 0.2 & 73.3 $\pm$ 0.2 \\
+ Self-Contrast & 80.2 $\pm$ 0.2 & 69.8 $\pm$ 0.1 & 82.5 $\pm$ 0.1 & 71.7 $\pm$ 0.1 & 84.7 $\pm$ 0.2 & 73.6 $\pm$ 0.2 \\
+ MAD & 81.0 $\pm$ 0.1 & 70.5 $\pm$ 0.2 & \underline{83.6} $\pm$ 0.1 & 72.4 $\pm$ 0.1 & 85.5 $\pm$ 0.2 & \underline{74.7} $\pm$ 0.1 \\
+ CFMAD & \underline{81.3} $\pm$ 0.1 & \underline{70.8} $\pm$ 0.1 & 83.3 $\pm$ 0.1 & \underline{72.7} $\pm$ 0.1 & \underline{85.8} $\pm$ 0.2 & 74.4 $\pm$ 0.2 \\
+ SEIMAD (Ours) & \textbf{81.8} $\pm$ 0.2 & \textbf{71.3} $\pm$ 0.2 & \textbf{84.1} $\pm$ 0.1 & \textbf{73.2} $\pm$ 0.2 & \textbf{86.3} $\pm$ 0.2 & \textbf{75.2} $\pm$ 0.3 \\
\midrule
GPT-3.5-turbo-0613 & 80.3 $\pm$ 0.1 & 68.2 $\pm$ 0.2 & 84.0 $\pm$ 0.1 & 72.9 $\pm$ 0.2 & 84.9 $\pm$ 0.2 & 73.4 $\pm$ 0.2 \\
+ CoT & 80.6 $\pm$ 0.2 & 68.5 $\pm$ 0.2 & 84.3 $\pm$ 0.1 & 73.2 $\pm$ 0.1 & 85.2 $\pm$ 0.2 & 73.7 $\pm$ 0.2 \\
+ Self-Reflection & 80.5 $\pm$ 0.2 & 68.4 $\pm$ 0.2 & 83.8 $\pm$ 0.1 & 72.7 $\pm$ 0.1 & 84.8 $\pm$ 0.2 & 73.3 $\pm$ 0.2 \\
+ Self-Consistency & 80.8 $\pm$ 0.2 & 68.7 $\pm$ 0.2 & 84.2 $\pm$ 0.1 & 73.1 $\pm$ 0.1 & 85.1 $\pm$ 0.2 & 73.6 $\pm$ 0.2 \\
+ Self-Contrast & 81.0 $\pm$ 0.2 & 68.9 $\pm$ 0.2 & 84.4 $\pm$ 0.1 & 73.3 $\pm$ 0.1 & 85.3 $\pm$ 0.2 & 73.8 $\pm$ 0.2 \\
+ MAD & 81.3 $\pm$ 0.2 & 69.2 $\pm$ 0.2 & 84.7 $\pm$ 0.1 & 73.6 $\pm$ 0.1 & 85.5 $\pm$ 0.2 & 74.0 $\pm$ 0.2 \\
+ CFMAD & \underline{81.5} $\pm$ 0.1 & \underline{69.4} $\pm$ 0.1 & \underline{84.9} $\pm$ 0.1 & \underline{73.8} $\pm$ 0.1 & \underline{85.7} $\pm$ 0.2 & \underline{74.2} $\pm$ 0.1 \\
+ SEIMAD (Ours) & \textbf{81.9} $\pm$ 0.2 & \textbf{69.8} $\pm$ 0.2 & \textbf{85.3} $\pm$ 0.2 & \textbf{74.2} $\pm$ 0.2 & \textbf{86.1} $\pm$ 0.2 & \textbf{74.6} $\pm$ 0.2 \\
\bottomrule
\end{tabular}
  }
\end{table}

\subsection{Ablation analysis}
To investigate the contribution of each component in the SEIMAD framework, we conduct ablation studies by progressively removing key elements.
Without loss of generality, all experiments are performed using GPT-3.5-turbo-0613 across the full reasoning and translation datasets. 
Specifically, we consider the following variants of the SEIMAD framework:

\textbf{SEIMAD-w/o-Elenchus}:Removes the Socratic questioning framework. The critic agent simply points out potential errors without structured questioning of definitions, premises, or counterexamples.

\textbf{SEIMAD-w/o-Iterative}:Limits the debate to a single round, eliminating iterative refinement.

\textbf{SEIMAD-w/o-Judge}:Removes the independent judge agent, using the assistant's final response as output.

Table~\ref{tab:ablation} and Table~\ref{tab:ablation2} show that different ablations lead to distinct patterns of performance degradation. First, removing the Socratic elenchus results in the largest drops across almost all datasets, with particularly pronounced degradation on SVAMP and GSM8K. A plausible reason is that structured questioning over definitions, assumptions, and counterexamples is critical for exposing and correcting multi-step logical errors, while a critic without such structure provides weaker guidance, leading to less effective correction. Second, when the iterative mechanism is removed, the performance decreases more moderately but consistently. This suggests that although a single round of critique can already address some errors, multiple rounds allow the model to progressively refine earlier responses and correct deeper or more subtle mistakes, which would otherwise persist after only one interaction. Third, removing the Judge also leads to noticeable degradation. One possible explanation is that relying solely on the Assistant's final response increases the risk of premature or biased conclusions, whereas an independent Judge can aggregate the full debate trajectory and select the most consistent reasoning path, which is particularly important for tasks involving competing multi-step solutions.

\begin{table}[htbp]
  \centering
  \caption{\label{tab:ablation} Ablation studies on the effectiveness of our Socratic Elenchus debate component on reasoning datasets.}
  \begin{tabular}{lcccc}
  \toprule
  Method         & TruthfulQA & CommonsenseQA & SVAMP & GSM8K \\ \midrule
  Full SEIMAD         & 64.1 & 80.9 & 91.9 & 88.7 \\
  -w/o-Elenchus   & 57.3 & 74.6 & 83.1 & 79.2 \\
  -w/o-Iterative    & 59.6 & 76.3 & 85.4 & 81.0 \\
  -w/o-Judge   & 60.1 & 77.2 & 86.8 & 83.7 \\ \bottomrule
  \end{tabular}
\end{table}

\begin{table}[htbp]
  \centering
  \caption{\label{tab:ablation2} Ablation studies on the effectiveness of our Socratic Elenchus debate component on translation dataset.}
  \resizebox{\linewidth}{!}{
  \begin{tabular}{lcccccc}
  \toprule
  \multirow{2}{*}{Method} & \multicolumn{2}{c}{Lexical} & \multicolumn{2}{c}{Contextless} & \multicolumn{2}{c}{Contextual} \\\cline{2-7} 
                          & COMET        & BLEURT       & COMET          & BLEURT         & COMET         & BLEURT         \\ \midrule
  Full SEIMAD                  & 81.8 & 69.7 & 85.2 & 74.1 & 86.0 & 74.5 \\
  -w/o-Elenchus            & 77.3 & 66.4 & 80.7 & 70.6 & 81.5 & 71.0 \\
  -w/o-Iterative             & 78.6 & 67.1 & 82.3 & 71.8 & 83.4 & 72.4 \\
  -w/o-Judge          & 79.1 & 67.8 & 83.0 & 72.4 & 84.1 & 73.1 \\ \bottomrule
  \end{tabular}  }
  \end{table}

\subsection{Hyperparameter analysis}
We further analyze the sensitivity of SEIMAD to two hyperparameters, i.e., the maximum number of debate rounds and the generation temperature. 
For both experiments, we use GPT-3.5-turbo on reasoning datasets and vary one parameter at a time while keeping the others fixed.
The default values of maximum debate round and temperature are set to 2 and 0.2 respectively.
These two hyperparameters are chosen from commonly used ranges in LLM inference and reflect a practical trade-off between performance and computational cost. In particular, increasing the number of debate rounds leads to more multi-turn interactions and higher inference cost, while the temperature is selected from the standard range $[0,1]$ to control the randomness of generation. Our goal here is not to exhaustively tune these parameters, but to examine whether SEIMAD is sensitive to choices within these ranges.

\begin{figure}[htbp]
  \centering
  \subfigure[Accuracy vs. Max Debate Rounds]{
		\includegraphics[width=0.46\linewidth]{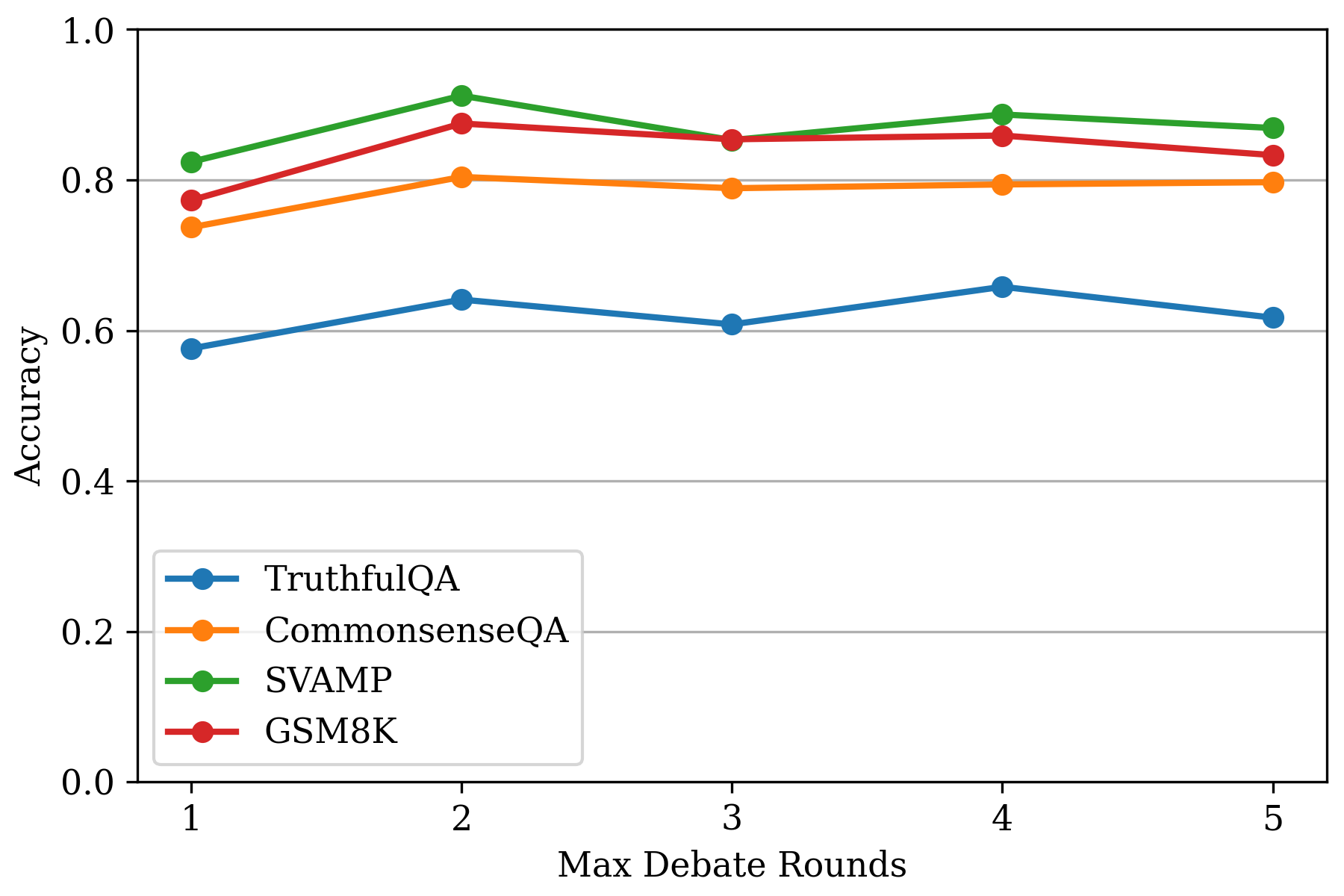} \label{Rounds}}
  \subfigure[Accuracy vs. Generation Temperature]{
		\includegraphics[width=0.46\linewidth]{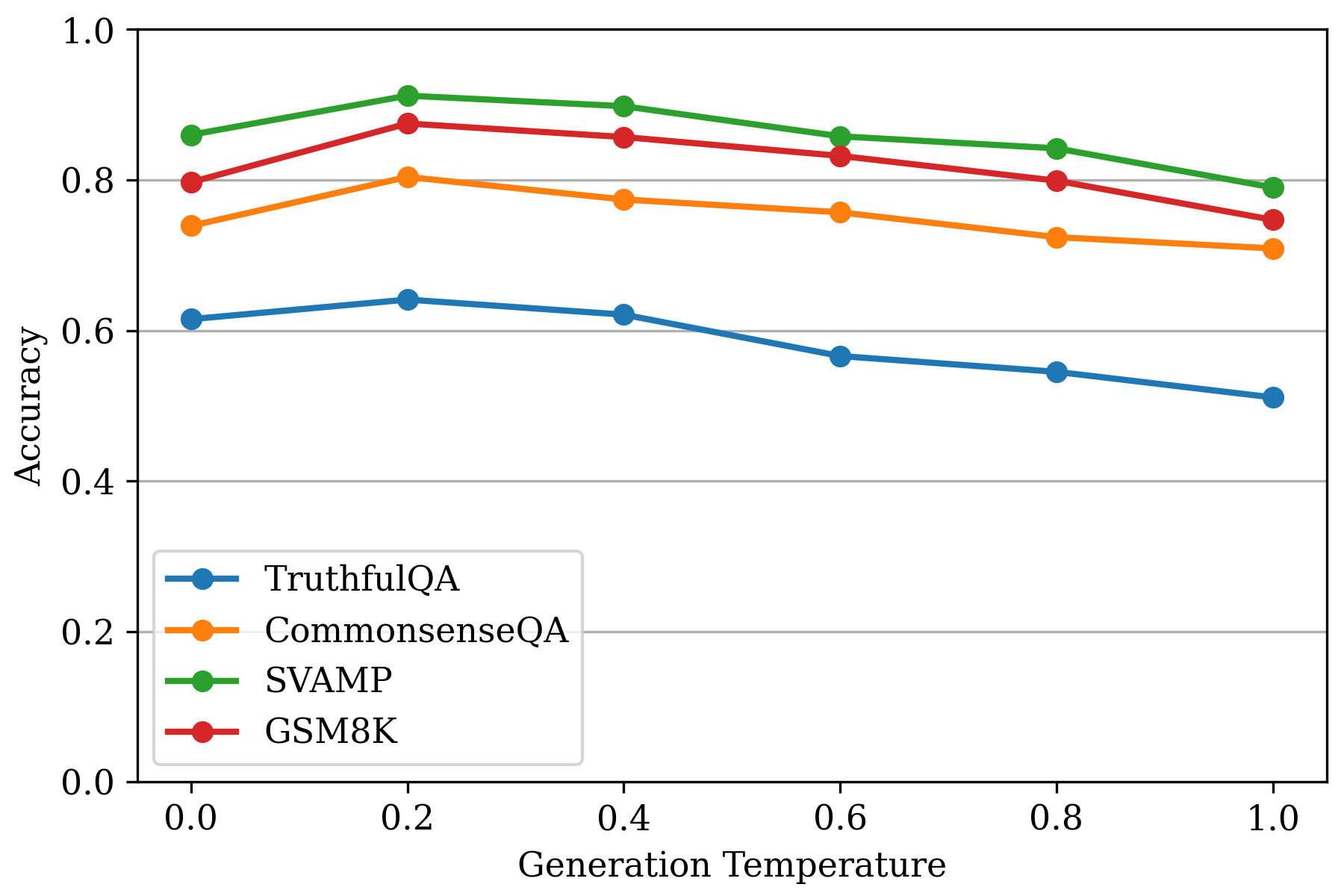} \label{Temperature}}
  \caption{Effects of hyperparameters on SEIMAD performance across datasets.}
  \label{fig:hyperparameter_analysis}
\end{figure}

\textbf{Max debate rounds.} 
Figure~\ref{Rounds} shows the effect of varying the maximum number of debate rounds from 1 to 5.  
Accuracy improves substantially when increasing from 1 to 2 rounds across all tasks. 
For example, accuracy on SVAMP improves from 82.4\% to 91.2\%, and on GSM8K from 77.3\% to 87.5\%.  
However, performance fluctuates as the number of rounds increases further.  
Notably, the performance on TruthfulQA and SVAMP slightly dips after 3 rounds, suggesting possible over-refinement or noise accumulation.  
This implies that 2–3 rounds offer the best trade-off between performance and computational cost, and that additional rounds do not consistently yield further gains.

\textbf{Generation temperature.} 
Figure.~\ref{Temperature} illustrates the impact of generation temperature on SEIMAD's accuracy.   
Results show that moderate temperatures, i.e., 0.2–0.4, consistently perform best.    
For instance, on CommonsenseQA, accuracy peaks at 80.4\% with a temperature of 0.2 and gradually declines to 70.9\% at temperature 1.0.    
A similar pattern is observed on GSM8K and SVAMP, where performance degrades as randomness increases.    
Interestingly, TruthfulQA shows a peak at 0.2 but maintains relatively stable performance across 0.0–0.4.    
These results suggest that low-to-moderate temperatures are most effective for SEIMAD's multi-agent interactions, balancing factuality with diversity.

\subsection{Prompt Template Sensitivity Analysis}
We further analyze the effect of critic prompt template variations on SEIMAD.
For this experiment, we use GPT-3.5-turbo on reasoning datasets and vary the critic prompt template while keeping all other settings fixed.
The temperature is set to 0.2 and the maximum debate rounds are set to 2.

In addition to the default template, we construct two alternative variants.
All variants retain the same three questioning dimensions, namely questioning definitions, questioning premises, and questioning through counterexamples.
The first variant rewrites the questioning instructions using different linguistic expressions while preserving their original intent.
The second variant maintains the same content but changes the order in which the three questioning dimensions are presented.
The full prompt templates used in this analysis are provided in~\ref{sec:prompt_sensitivity}.

\begin{table}[htbp]
\centering
\caption{Prompt template sensitivity analysis on reasoning datasets.\label{tab:prompt_sensitivity}}
\begin{tabular}{lcccc}
\toprule
Template       & TruthfulQA & CommonsenseQA & SVAMP & GSM8K \\ \midrule
Default        & 64.1       & 80.9          & 91.9  & 88.7  \\
Paraphrased    & 63.9       & 78.9          & 88.7  & 86.9  \\
Order-Shuffled & 62.3       & 81.4          & 90.2  & 88.3  \\ \bottomrule
\end{tabular}
\end{table}

Table~\ref{tab:prompt_sensitivity} reports performance under different prompt templates.
Accuracy varies within a narrow range across datasets, and no template consistently achieves superior performance.
These results indicate that variations in critic prompt formulation do not substantially affect the final outputs of SEIMAD when the three questioning dimensions are preserved.

\subsection{Inference Efficiency Analysis}
Inference efficiency is an important consideration for practical deployment of multi-agent debate frameworks, as both token consumption and end-to-end latency directly affect operational cost and user experience. 
All experiments in this section are conducted on TruthfulQA dataset, using GPT-3.5-turbo with the maximum debate rounds set to 2 under the same experimental setting.

\textbf{Token cost.}
We first analyze token consumption across different methods, as shown in Table~\ref{tab:token_cost}.
For each data instance, we report the number of prompts per sample, the average tokens per prompt, and the total tokens per sample.
Although SEIMAD introduces additional token usage compared to single-agent methods, its total token cost remains lower than other multi-agent debate frameworks such as MAD and CFMAD.

\begin{table}[htbp]
  \centering
  \caption{Token Costs of different methods. \label{tab:token_cost}}
  \begin{tabular}{lccc}
  \toprule
  Method           & Prompts/Sample & Tokens/Prompt & Tokens/Sample \\ \midrule
  CoT              &      1         &    114.52     & 114.52        \\
  Self-Reflection  &     3          &    284.49     & 853.47        \\
  Self-Consistency &     7          &    125.53     & 878.71        \\
  Self-Contrast    &     6          &    384.05     & 2304.30       \\
  MAD              &    10          &    283.84     & 2838.40       \\
  CFMAD            &    10          &    275.93     & 2759.30       \\
  SEIMAD (Ours)    &    7           &    304.47     & 2131.29       \\ \bottomrule
  \end{tabular}
\end{table}

\textbf{Inference latency.}
We further measure the average processing time per sample in order to evaluate end-to-end inference latency, which is defined as the elapsed time from submitting a sample to obtaining the final answer, including all intermediate multi-agent interactions and debate rounds within the SEIMAD framework. 
The reported values correspond to the average processing time computed over all test instances under the same experimental setting, thereby reflecting the overall latency characteristics of each method. 
As shown in Table~\ref{tab:latency}, SEIMAD incurs higher latency than single-agent baselines due to its multi-round interaction mechanism, while remaining lower than existing multi-agent debate frameworks such as MAD and CFMAD.
\begin{table}[htbp]
  \centering
  \caption{Average inference time per sample (in seconds). \label{tab:latency}}
  \begin{tabular}{lc}
  \toprule
  Method & Inference Time \\ \midrule
  CoT              & 6.6 \\
  Self-Reflection  & 39.7 \\
  Self-Consistency & 40.4 \\
  Self-Contrast    & 68.7 \\
  MAD              & 85.4 \\
  CFMAD            & 82.2 \\
  SEIMAD (Ours)    & 72.7 \\ \bottomrule
  \end{tabular}
\end{table}

\section{Conclusions}
In this paper, we propose SEIMAD, a Socratic elenchus-inspired multi-agent debate framework designed to mitigate hallucinations in LLMs.
By drawing inspiration from classical dialectical reasoning, SEIMAD integrates critical questioning, role-based agent collaboration, and iterative epistemic questioning to foster conceptual clarity and factual accuracy.
Unlike prior self-reflection or adversarial debate methods, SEIMAD emphasizes mutual understanding over mere opposition, enabling agents to detect and resolve semantic ambiguities and reasoning flaws in a structured manner.
Extensive experiments across diverse tasks demonstrate that SEIMAD consistently outperforms strong baselines, such as self-correction and existing multi-agent debate frameworks.

Nevertheless, our framework has several limitations.
SEIMAD incurs higher token usage compared to simpler post-hoc correction methods,
which may affect latency and monetary cost in real-time or large-scale deployment scenarios.
In practice, this makes the framework more suitable for settings where accuracy and reliability are critical, such as decision support or offline analysis, rather than strictly latency-sensitive applications.
Compared with adversarial debate frameworks, SEIMAD emphasizes clarification-driven questioning rather than enforcing fixed opposing stances. While this design promotes stable and focused interactions, it may limit the diversity of alternative hypotheses explored during the debate in some cases.
Additionally, the success of the debate relies heavily on the prompting strategy and the reasoning capability of the underlying LLMs,
and the benefits may be reduced for models with limited capacity.

Future work may explore more token-efficient implementations and adaptive debate round control to further improve the practical efficiency of SEIMAD. More importantly, we will investigate how SEIMAD can be generalized to other datasets and application domains beyond the tasks studied in this paper. In particular, the framework can be extended to reasoning-intensive tasks such as open-domain question answering, fact verification, and multi-hop reading comprehension, where hallucinations often stem from unsupported assumptions or incomplete evidence. Moreover, the role-based design of SEIMAD makes it amenable to integration with retrieval-augmented generation systems, where the critic can be adapted to question the relevance and reliability of retrieved evidence.

\section*{Acknowledgments}
This work was funded by the National Natural Science Foundation of China (62473136)

\appendix
\section{Prompt templates for all tasks}
\label{sec:prompt}
To ensure reproducibility, we present the prompt templates used in commonsense reasoning, mathematical reasoning and commonsense machine translation task.  
All prompts follow a structured format tailored to the task characteristics, and few-shot examples are inserted where applicable.  
Placeholders such as {Question} and {Assistant Reply} denote dynamic content during inference.
\subsection{Commonsense reasoning}
\noindent \textbf{Answer Generation}\\
\textit{Question:\{Question\}}\\
\textit{Instruction: Try to choose the correct option for the problem.}\\
\textit{Few-shot:$<$Question: A book is placed on a table. Which object is most likely under the book?}
\textit{Options: A. air \quad B. table surface \quad C. ceiling \quad D. cloud \quad E. window}
\textit{Judgement: The answer is option [B].}
\textit{Reasoning: The book rests on the table, so the table surface is directly under it.$>$}\\
\textit{Output Format:}\\
\textit{Judgement: The answer is option [X].}\\
\textit{Reasoning: [Your reasoning here]}.\\

\noindent \textbf{Socratic Elenchus for Critic}\\
\textit{Question:\{Question\}}\\
\textit{Assistant: \{Reply of assistant\}}\\
\textit{Instruction: The Assistant's answer may be wrong. From now on, act as a questioner who is good at Socratic Elenchus. Your goal is to critically examine Assistant's answer from following aspect:}\\
\textit{1. questioning definitions and concepts.}\\
\textit{2. questioning premises and assumptions.}\\
\textit{3. questioning based on counterexamples.}\\
\textit{Output Format:}\\
\textit{Socratic Elenchus: [Your elenchus here].}\\

\noindent \textbf{Refutation for Assistant}\\
\textit{Question:\{Question\}}\\
\textit{Assistant: \{Reply of assistant\}}\\
\textit{Critic: \{Reply of critic\}}\\
\textit{Instruction: As assistant, please objectively reflect on whether the critic's elenchus makes sense. If it makes sense, reach a consensus with critic, otherwise refute the critic's questioning. You can only choose one between reaching consensus or refuting.}\\
\textit{Output Format:}\\
\textit{Attitude: [reaching consensus / refuting].}\\
\textit{Reasoning: [Your reasoning here].}\\

\noindent \textbf{Socratic Elenchus for Critic}\\
\textit{Question:\{Question\}}\\
\textit{Assistant: \{Reply of assistan\}}\\
\textit{Instruction: If the assistant reaches a consensus with you, please provide an answer which is different from original answer:}\\
\textit{Output Format:}\\
\textit{Judgement: The answer is option [X].}\\
\textit{Reasoning: [Your reasoning here].}\\
\textit{Otherwise, continue to critically examine Assistant's answer from following aspect:}\\
\textit{1. questioning definitions and concepts.}\\
\textit{2. questioning premises and assumptions.}\\
\textit{3. questioning based on counterexamples.}\\
\textit{Output Format:}\\
\textit{Socratic Elenchus: [Your elenchus here].}\\

\noindent \textbf{Judge}\\
\textit{Question:\{Question\}}\\
\textit{Instruction: Which option is the answer to the question? The results of the analysis for each of the possible options are as follows:}\\
\textit{\{Debate Process\}}\\
\textit{As a neutral judge, after seeing the debate process above, do you think which option is the most appropriate answer for the given question? }\\
\textit{Output format:}\\
\textit{Judgement: The correct answer is Option [X]. }\\
\textit{Reasoning steps: [Your precise reasoning steps here] }\\

\subsection{Mathematical reasoning}
\noindent \textbf{Answer Generation}\\
\textit{Question:\{Question\}}\\
\textit{Instruction: Solve the problem step by step and provide a final answer.}\\
\textit{Few-shot:$<$Question: Tom has 5 apples. He buys 7 more apples and then gives 4 apples to his friend. How many apples does Tom have now?}
\textit{Judgement: The answer is [8].}
\textit{Reasoning: Tom starts with 5 apples, buys 7 to have 12, then gives away 4, leaving 8.$>$}\\
\textit{Output Format:}\\
\textit{Judgement: The answer is [X].}\\
\textit{Reasoning: [Your reasoning here]}.\\

\noindent \textbf{Socratic Elenchus for Critic}\\
\textit{Question:\{Question\}}\\
\textit{Assistant: \{Reply of assistant\}}\\
\textit{Instruction: The Assistant's answer may be wrong. From now on, act as a questioner who is good at Socratic Elenchus. Your goal is to critically examine Assistant's answer from following aspect:}\\
\textit{1. questioning definitions and concepts.}\\
\textit{2. questioning premises and assumptions.}\\
\textit{3. questioning based on counterexamples.}\\
\textit{Output Format:}\\
\textit{Socratic Elenchus: [Your elenchus here].}\\

\noindent \textbf{Refutation for Assistant}\\
\textit{Question:\{Question\}}\\
\textit{Assistant: \{Reply of assistant\}}\\
\textit{Critic: \{Reply of critic\}}\\
\textit{Instruction: As assistant, please objectively reflect on whether the critic's elenchus makes sense. If it makes sense, reach a consensus with critic, otherwise refute the critic's questioning. You can only choose one between reaching consensus or refuting.}\\
\textit{Output Format:}\\
\textit{Attitude: [reaching consensus / refuting].}\\
\textit{Reasoning: [Your reasoning here].}\\

\noindent \textbf{Socratic Elenchus for Critic}\\
\textit{Question:\{Question\}}\\
\textit{Assistant: \{Reply of assistan\}}\\
\textit{Instruction: If the assistant reaches a consensus with you, please provide an answer which is different from original answer:}\\
\textit{Output Format:}\\
\textit{Judgement: The answer is [X].}\\
\textit{Reasoning: [Your reasoning here].}\\
\textit{Otherwise, continue to critically examine Assistant's answer from following aspect:}\\
\textit{1. questioning definitions and concepts.}\\
\textit{2. questioning premises and assumptions.}\\
\textit{3. questioning based on counterexamples.}\\
\textit{Output Format:}\\
\textit{Socratic Elenchus: [Your elenchus here].}\\

\noindent \textbf{Judge}\\
\textit{Question:\{Question\}}\\
\textit{Instruction: What is the answer to the question? The results of the analysis for possible answers are as follows:}\\
\textit{\{Debate Process\}}\\
\textit{As a neutral judge, after seeing the debate process above, do you think what is the most appropriate answer for the given question? }\\
\textit{Output format:}\\
\textit{Judgement: The correct answer is [X]. }\\
\textit{Reasoning steps: [Your precise reasoning steps here] }\\

\subsection{Commonsense machine translation}
\noindent \textbf{Answer Generation}\\
\textit{Input Sentence:\{Chinese sentence\}}\\
\textit{Instruction: Translate the sentence into fluent and faithful English, while resolving any possible lexical or syntactic ambiguities using commonsense knowledge.}\\
\textit{Few-shot:$<$Input Sentence: \begin{CJK}{UTF8}{gbsn}我看到拿着望远镜的男人。\end{CJK}}
\textit{Translation: I saw the man who was holding a telescope.}
\textit{Reasoning: The phrase \begin{CJK}{UTF8}{gbsn}拿着望远镜的男人\end{CJK} most naturally modifies \begin{CJK}{UTF8}{gbsn}男人\end{CJK}, indicating the man is holding the telescope.$>$}\\
\textit{Output Format:}\\
\textit{Translation: [Your English translation].}\\
\textit{Reasoning: [Explain why this translation is correct]}.\\

\noindent \textbf{Socratic Elenchus for Critic}\\
\textit{Input Sentence:\{Chinese sentence\}}\\
\textit{Assistant: \{Reply of assistant\}}\\
\textit{Instruction: The Assistant's answer may be wrong. From now on, act as a questioner who is good at Socratic Elenchus. Your goal is to critically examine Assistant's answer from following aspect:}\\
\textit{1. questioning definitions and concepts.}\\
\textit{2. questioning premises and assumptions.}\\
\textit{3. questioning based on counterexamples.}\\
\textit{Output Format:}\\
\textit{Socratic Elenchus: [Your elenchus here].}\\

\noindent \textbf{Refutation for Assistant}\\
\textit{Input Sentence:\{Chinese sentence\}}\\
\textit{Assistant: \{Reply of assistant\}}\\
\textit{Critic: \{Reply of critic\}}\\
\textit{Instruction: As assistant, please objectively reflect on whether the critic's elenchus makes sense. If it makes sense, reach a consensus with critic, otherwise refute the critic's questioning. You can only choose one between reaching consensus or refuting.}\\
\textit{Output Format:}\\
\textit{Translation: [Your English translation].}\\
\textit{Reasoning: [Explain why this translation is correct]}.\\

\noindent \textbf{Socratic Elenchus for Critic}\\
\textit{Input Sentence:\{Chinese sentence\}}\\
\textit{Assistant: \{Reply of assistan\}}\\
\textit{Instruction: If the assistant reaches a consensus with you, please provide an answer which is different from original answer:}\\
\textit{Output Format:}\\
\textit{Translation: [Your English translation].}\\
\textit{Reasoning: [Explain why this translation is correct]}.\\
\textit{Otherwise, continue to critically examine Assistant's answer from following aspect:}\\
\textit{1. questioning definitions and concepts.}\\
\textit{2. questioning premises and assumptions.}\\
\textit{3. questioning based on counterexamples.}\\
\textit{Output Format:}\\
\textit{Socratic Elenchus: [Your elenchus here].}\\

\noindent \textbf{Judge}\\
\textit{Input Sentence:\{Chinese sentence\}}\\
\textit{Instruction: What is is the translation to the input sentence? The results of the analysis for the possible translations are as follows:}\\
\textit{\{Debate Process\}}\\
\textit{As a neutral judge, after seeing the debate process above, do you think what is the most appropriate English translation for the given Chinese sentence? }\\
\textit{Output format:}\\
\textit{Translation: [Your English translation].}\\
\textit{Reasoning steps: [Your precise reasoning steps here] }\\

\section{Prompt templates for sensitivity analysis}
\label{sec:prompt_sensitivity}
This section provides the additional critic prompt variants used in the prompt template sensitivity analysis.
The default critic template is identical to the one presented in~\ref{sec:prompt} and is not repeated here.

\noindent \textbf{Paraphrased Template}\\
\textit{Question:\{Question\}}\\
\textit{Assistant: \{Reply of assistant\}}\\
\textit{Instruction: The Assistant's answer may contain inaccuracies. Please carefully examine the reasoning by focusing on the following aspects:}\\
\textit{1. clarify how key terms are defined or interpreted.}\\
\textit{2. examine whether underlying assumptions are justified.}\\
\textit{3. consider whether counterexamples challenge the conclusion.}\\
\textit{Output Format:}\\
\textit{Socratic Elenchus: [Your analysis here].}\\

\noindent \textbf{Order-Shuffled Template}\\
\textit{Question:\{Question\}}\\
\textit{Assistant: \{Reply of assistant\}}\\
\textit{Instruction: The Assistant's answer may be wrong. From now on, act as a questioner who is good at Socratic Elenchus. Your goal is to critically examine Assistant's answer from following aspect:}\\
\textit{1. questioning based on counterexamples.}\\
\textit{2. questioning premises and assumptions.}\\
\textit{3. questioning definitions and concepts.}\\
\textit{Output Format:}\\
\textit{Socratic Elenchus: [Your elenchus here].}\\

\section{Statistical significance analysis}
\label{sec:significance}
We conducted formal significance testing comparing SEIMAD with the strongest baseline, i.e., CFMAD. For reasoning tasks with binary accuracy, we employed McNemar's test for paired nominal outcomes, which evaluates whether the off-diagonal (discordant) counts differ between the two methods. For translation tasks with continuous sentence-level quality scores, i.e., COMET and BLEURT, we used the Wilcoxon signed-rank test, a non-parametric paired test that does not assume normality. Since we perform multiple hypothesis tests across backbones and datasets, uncorrected $p$-values would inflate the expected number of false positives. We therefore apply Benjamini-Hochberg false discovery rate (FDR) correction within each task family, i.e., reasoning and translation, to control the expected proportion of false discoveries while maintaining statistical power.

As shown in Table~\ref{tab:significance_reasoning}, SEIMAD achieves statistically significant improvements over CFMAD on most reasoning benchmarks, particularly on SVAMP and GSM8K across different backbones, indicating consistent gains on mathematical reasoning tasks. On CommonsenseQA and TruthfulQA, the improvements are more moderate, and several comparisons do not reach statistical significance after FDR correction, suggesting that while SEIMAD tends to outperform the baseline on average, the margin is relatively small for these datasets and may vary across models.
For machine translation, Table~\ref{tab:significance_translation_compact} shows that SEIMAD yields statistically significant gains over CFMAD on the majority of backbone–subset combinations. Notably, improvements on the Lexical and Contextual subsets are consistently significant across all backbones, reflecting the effectiveness of SEIMAD in mitigating hallucinations related to lexical choice and contextual consistency. In contrast, some results on the Contextless subset exhibit weaker significance, which may indicate that when less contextual ambiguity is present, the advantage of Socratic-style questioning becomes less pronounced. Overall, these results provide statistical support for the robustness of SEIMAD, while also highlighting that its benefits are more substantial on challenging settings where hallucinations are more likely to occur.

\begin{table}[htbp]
\centering
\caption{Statistical significance tests comparing SEIMAD with CFMAD on reasoning benchmarks. McNemar's test is used for binary classification accuracy. P-values are adjusted for multiple comparisons using the Benjamini-Hochberg FDR method.}
\label{tab:significance_reasoning}
  \resizebox{\linewidth}{!}{
\begin{tabular}{lcccc}
\toprule
\textbf{Backbone} & \textbf{Dataset} & \textbf{SEIMAD} & \textbf{CFMAD} & \textbf{$p$-value} \\
\midrule
LLaMA2-7B & TruthfulQA & 50.4 & 47.2 & 0.027 \\
LLaMA2-7B & CommonsenseQA & 64.6 & 64.9 & 0.834 \\
LLaMA2-7B & SVAMP & 69.1 & 66.1 & 0.018 \\
LLaMA2-7B & GSM8K & 27.4 & 24.9 & 0.031 \\
\midrule
LLaMA3-8B & TruthfulQA & 52.9 & 53.6 & 0.684 \\
LLaMA3-8B & CommonsenseQA & 79.2 & 76.9 & 0.034 \\
LLaMA3-8B & SVAMP & 87.2 & 84.8 & 0.031 \\
LLaMA3-8B & GSM8K & 65.1 & 62.5 & 0.027 \\
\midrule
DeepSeek-V3-0324 & TruthfulQA & 65.9 & 63.4 & 0.093 \\
DeepSeek-V3-0324 & CommonsenseQA & 83.4 & 81.1 & 0.034 \\
DeepSeek-V3-0324 & SVAMP & 92.2 & 91.1 & 0.356 \\
DeepSeek-V3-0324 & GSM8K & 79.3 & 76.9 & 0.031 \\
\midrule
GPT-3.5-turbo-0613 & TruthfulQA & 65.4 & 65.7 & 0.834 \\
GPT-3.5-turbo-0613 & CommonsenseQA & 81.4 & 79.3 & 0.084 \\
GPT-3.5-turbo-0613 & SVAMP & 92.2 & 89.6 & 0.027 \\
GPT-3.5-turbo-0613 & GSM8K & 88.5 & 84.4 & 0.018 \\
\bottomrule
\end{tabular}}
\end{table}

\begin{table}[htbp]
\centering
\caption{Statistical significance tests comparing SEIMAD with CFMAD on CommonMT. Wilcoxon signed-rank test is used for continuous translation scores. P-values are adjusted for multiple comparisons using the Benjamini-Hochberg FDR method.}
\label{tab:significance_translation_compact}
  \resizebox{\linewidth}{!}{
\begin{tabular}{llc}
\toprule
\textbf{Backbone} & \textbf{Subset (Metric)} & \textbf{$p$-value} \\
\midrule
Llama2-7B & Lexical (COMET) &$<$0.0001 \\
Llama2-7B & Lexical (BLEURT) & $<$0.0001 \\
Llama2-7B & Contextless (COMET) & 0.043 \\
Llama2-7B & Contextless (BLEURT) & 0.042 \\
Llama2-7B & Contextual (COMET) & 0.025 \\
Llama2-7B & Contextual (BLEURT) & 0.043 \\
\midrule
Llama3-8B & Lexical (COMET) & 0.016 \\
Llama3-8B & Lexical (BLEURT) & 0.016 \\
Llama3-8B & Contextless (COMET) & 0.043 \\
Llama3-8B & Contextless (BLEURT) & 0.047 \\
Llama3-8B & Contextual (COMET) & 0.018 \\
Llama3-8B & Contextual (BLEURT) & 0.042 \\
\midrule
DeepSeek-V3-0324 & Lexical (COMET) & 0.016 \\
DeepSeek-V3-0324 & Lexical (BLEURT) & 0.018 \\
DeepSeek-V3-0324 & Contextless (COMET) & 0.0007 \\
DeepSeek-V3-0324 & Contextless (BLEURT) & 0.018 \\
DeepSeek-V3-0324 & Contextual (COMET) & 0.018 \\
DeepSeek-V3-0324 & Contextual (BLEURT) & 0.003 \\
\midrule
GPT-3.5-turbo-0613 & Lexical (COMET) & 0.042 \\
GPT-3.5-turbo-0613 & Lexical (BLEURT) & 0.043 \\
GPT-3.5-turbo-0613 & Contextless (COMET) & 0.042 \\
GPT-3.5-turbo-0613 & Contextless (BLEURT) & 0.043 \\
GPT-3.5-turbo-0613 & Contextual (COMET) & 0.042 \\
GPT-3.5-turbo-0613 & Contextual (BLEURT) & 0.043 \\
\bottomrule
\end{tabular}}
\end{table}

\bibliographystyle{elsarticle-num} 
\bibliography{mybib}
\end{document}